# Agentic AI in Project Management

Carlos J. Costa
ISEG – Lisbon School of Economics & Management,
Universidade de Lisboa, Portugal
cjcosta@iseg.ulisboa.pt

***Abstract*—The rapid integration of Artificial Intelligence (AI) into organizational workflows is inducing a structural transformation in Project Management (PM), shifting operational paradigms from statistical forecasting and prompt-driven content synthesis toward bounded autonomous execution. However, the extant literature frequently mixes commercial product nomenclature with underlying computational architectures, obscuring critical distinctions in autonomy, system design, and governance risk. This study establishes a vendor-neutral conceptual taxonomy, formulates a reference architecture with four layers for multi-agent PM orchestration, and develops a risk-stratified governance framework grounded in Sociotechnical Systems (STS) theory. The study uses a hybrid methodology that combines conceptual theory-building with design science, in three phases: a literature synthesis, a typology based on cognitive and operational dimensions, and the construction of design artifacts. The resulting framework delineates discriminative, reactive generative, and stateful agentic AI paradigms, specifies the technical layers required for multi-agent coordination, and calibrates human oversight across three risk-stratified regimes to preserve human justificatory authorship. By bridging technical multi-agent engineering with organizational governance theory, this research provides a foundational theoretical apparatus, an architectural blueprint for Project Management Offices (PMOs), and three testable propositions to guide empirical inquiry.**

## I. INTRODUCTION

Project management constitutes a complex sociotechnical discipline characterized by continuous coordination, dynamic resource allocation, risk anticipation, and multi-stakeholder alignment across non-linear workflows [1]. Over the past decade, computational augmentation within Project Management Offices (PMOs) has progressed through distinct technological waves. Initial implementations relied upon deterministic rule engines and discriminative statistical models to forecast schedule variance and cost overruns. Subsequently, the emergence of Large Language Models (LLMs) and Generative AI (GenAI), increasingly accessible to non-specialist users [2], enabled conversational interfaces capable of drafting documentation, summarizing unstructured communications, and assisting with scope articulation [3].

Despite these advances, conventional GenAI systems remain fundamentally reactive and stateless. They operate within single-turn stimulus-response boundaries, depend upon continuous human prompt engineering, and lack direct agency to manipulate external enterprise states [4]. The emergence of Agentic AI overcomes these limitations by embedding foundation models within persistent control loops involving perception, planning, action, and observation, which enables computational systems to pursue declarative, high-level objectives across integrated digital infrastructures [5].

Rapid industrial deployment has outpaced theoretical consolidation, leaving extant scholarship with three critical limitations. First, commercial product labels such as proprietary assistants are frequently conflated with underlying computational architectures, which obscures functional boundaries between stochastic text generation and stateful autonomous execution. Second, while computer science research advances multi-agent orchestration frameworks, project management scholarship lacks a unified reference architecture mapping these technical components to enterprise PMO workflows. Third, granting computational agents write-access to enterprise tools introduces novel sociotechnical vulnerabilities, including cascading execution errors, epistemic complacency, unauthorized scope modification, and accountability dilution, that static information technology governance models fail to address [6], [7].

To resolve these deficiencies, this study investigates how artificial intelligence paradigms in project management can be systematically differentiated along orthogonal dimensions of cognitive capability and operational autonomy (RQ1). It further examines what modular system architecture is required to operationalize stateful, multi-agent AI systems within enterprise PMO environments (RQ2), and how organizations should calibrate human oversight and decision accountability across varying levels of agentic autonomy (RQ3).

## II. METHODOLOGY AND RESEARCH DESIGN

In nascent, rapidly evolving technological domains where longitudinal organizational datasets remain scarce, conceptual theory-building provides essential analytical scaffolding prior to large-scale empirical testing [8], [9]. Accordingly, this study adopts a hybrid Conceptual Theory-Building and Design-Science Synthesis methodology that integrates typological theorizing [10] with prescriptive architectural artifact construction [11].

### *A. Theoretical Grounding in Sociotechnical Systems Theory*

To avoid technological determinism, the analytical design is anchored in Sociotechnical Systems (STS) theory [12], [13]. STS suggests that organizational effectiveness depends upon the joint optimization of two interdependent subsystems. The technical subsystem includes computational algorithms, memory architectures, state machines, and enterprise Application Programming Interfaces (APIs), whereas the social subsystem encompasses managerial roles, cognitive workflows, justificatory accountability structures, and institutional norms. Applying STS to Agentic AI illuminates how introducing autonomous computational actors alters human agency, necessitating deliberate structural alignment between technical autonomy and human oversight, as in other human–autonomy teaming contexts such as aviation [14].

### *B. Three-Phase Analytical Protocol*

The analysis proceeds in three phases. It begins with a review of the literature, then organizes the concepts found there into a small set of distinct types and finally builds an architecture and a governance model on those types. In the first phase, a hermeneutic literature review [15] covered three areas: Information Systems and Project Management, Software Engineering and Multi-Agent Systems, and AI Ethics and Algorithmic Governance. The review drew mainly on scholarly work from 2024 to 2026 (for example [16], [4], [6], [3], [5]), together with foundational methodological texts, and left out commercial marketing material so that the concepts could be discussed independently of vendors.

In the second phase, the recurring constructs identified in the review were organized into a taxonomy. Following Jaakkola’s guidance on designing conceptual articles [8] and the logic of typological theorizing [10], constructs were classified along explicit dimensions instead of ad hoc categories. The choice of dimensions drew on established principles of taxonomy development in information systems [17], which start from a meta-characteristic, here the level of cognitive capability and operational autonomy of the system and call for dimensions that are mutually exclusive and collectively exhaustive. Vendor branding was deliberately excluded as a criterion, and each construct was described along five dimensions: primary cognitive function, operational interaction mode, system and memory scope, project management application, and managerial governance role. Cross-classifying these dimensions yielded three distinct types, which clarify terminology that is currently used loosely. Following Doty and Glick [10], these types are treated as ideal types, that is, analytical constructs that support theoretical claims, and not as empirical clusters. They serve the analytical and descriptive function that Gregor [18] attributes to theories for analysis, and they provide the basis for the explanatory propositions formulated later.

In the third phase, following Design Science Research principles [11], [19], the requirements that emerged were turned into two design artifacts: a reference architecture with four layers describing the technical infrastructure of stateful multi-agent project management systems, and a three-tier governance matrix that links task risk profiles to forms of human oversight. In line with the view of Whetten [9] on what makes a theoretical contribution, the relations between architectural modularity, oversight calibration, and organizational outcomes are stated as propositions that can be tested empirically.

## III. CONCEPTUAL TAXONOMY OF ARTIFICIAL INTELLIGENCE IN PROJECT MANAGEMENT

RQ1 asks how artificial intelligence paradigms in project management can be systematically differentiated along the dimensions of cognitive capability and operational autonomy. Answering it requires categorizing computational paradigms within project management along a continuum of cognitive function and operational autonomy [4], [5]. Table I summarizes the resulting taxonomy.

TABLE I. CONCEPTUAL TAXONOMY OF ARTIFICIAL INTELLIGENCE IN PROJECT MANAGEMENT

| Analytical Dimension | Discriminative and Predictive AI | Generative AI (Conversational Assistants) | Agentic AI Systems (Autonomous Orchestrators) |
| --- | --- | --- | --- |
| Primary Cognitive Function | Statistical classification, pattern recognition, and quantitative forecasting. | Stochastic synthesis of unstructured or semi-structured content artifacts. | Goal decomposition, multi-step planning, tool execution, and self-correction. |
| Operational Interaction Mode | Batch processing or deterministic rule-triggered execution. | Reactive and stateless single-turn stimulus-response via human prompt. | Proactive and stateful closed-loop execution toward high-level goals. |
| System and Memory Scope | Narrow, domain-specific tabular datasets and static feature spaces. | Bounded by immediate context window; lacks native external state mutation. | Persistent working and long-term memory integrated with enterprise APIs. |
| Primary PM Applications | Schedule slippage prediction, cost variance modeling, and anomaly detection. | Drafting charters, summarizing meeting transcripts, and generating reports. | Dynamic critical path re-planning, automated risk triage, and cross-tool orchestration. |
| Governance and Managerial Role | Quantitative analyst interpreting probabilistic model outputs. | Prompt engineer and editorial reviewer validating generated text. | Sociotechnical governor calibrating oversight gates across risk tiers. |

The first category includes Discriminative and Predictive AI, which includes classical Machine Learning [20], Deep Learning [21], and deterministic Robotic Process Automation (RPA) [22], [23], [24]. This is the AI paradigm that has been present in project management the longest. Surveys of AI approaches in the field show it concentrated on estimation, scheduling, risk prediction, and project control [25], [26], and studies of project managers’ expectations anticipate effects across most knowledge areas [26], [27]. The learning-based models in this category estimate conditional probability distributions $P(Y \mid X)$ from historical project data [28], and are used to classify artifacts, optimize schedules, or forecast quantitative outcomes such as schedule slippage or budget variance [29], as well as financial time series such as cryptocurrency prices [30]. They perform well on bounded, well-defined tasks, but their use in project settings depends on the availability and quality of historical data [31]. Because they operate within static feature spaces and fixed decision rules, they cannot synthesize new content or act beyond the task for which they were trained or programmed.

The second category consists of Generative AI, which includes foundation models and LLMs trained to model joint probability distributions $P(X)$ and generate novel unstructured or semi-structured artifacts such as project charters, source code, and risk registers. These systems have become broadly accessible to non-specialist users through conversational interfaces [2], [32], which explains their rapid diffusion across industries and the attention given to their economic and societal effects [33]. Within project management workflows, standalone GenAI operates as a reactive, single-turn conversational assistant [4]. Execution is strictly initiated by human prompts, and the system possesses no autonomous capacity to verify external ground truth or execute state-changing transactions. Its value in practice therefore depends on how meaningfully and responsibly people use it, which in turn is shaped by AI literacy and individual usage profiles [32], [34].

The third category represents Agentic AI, which constitutes a higher-order system architecture that encapsulates foundation models within an autonomous control loop [4]. Rather than merely generating linguistic outputs, an agentic system accepts declarative, high-level objectives, decomposes them into executable sub-tasks, retrieves persistent contextual memory, invokes external APIs, evaluates environmental feedback, and iteratively refines its execution trajectory with bounded human intervention [16], [5]. Recent surveys describe such systems as combining perception, planning, memory, tool use, and collaboration among multiple agents [35], [36]. Agentic AI therefore differs from the earlier paradigms in kind and not only in degree: predictive models and RPA execute fixed tasks [22], [24], and generative assistants respond to prompts [4], whereas agentic systems pursue goals over time. This autonomy changes the human role from operating a tool to supervising a collaborator, as in other human–autonomy teaming contexts [14], which makes the calibration of oversight and users’ AI literacy decisive for safe adoption [34].

# IV. REFERENCE ARCHITECTURE FOR AGENTIC PROJECT MANAGEMENT

RQ2 asks what modular system architecture is required to operationalize stateful, multi-agent AI systems within enterprise PMO environments. Answering it requires moving from monolithic conversational interfaces to modular, stateful architectures that can operate within enterprise PMO environments [3]. Table II summarizes the layers and their sources. Building on recent advances in LLM-based multi-agent systems [16], [37], [38] and on survey work that characterizes agentic systems by their components [35], [36], the proposed reference architecture comprises four interdependent layers. The cognitive reasoning core decides what to do; persistent memory grounds those decisions in organizational knowledge; action interfaces carry them out in enterprise tools; and an orchestration and guardrail layer controls the whole loop and keeps authority with humans. Subsection E then shows how the architecture applies across the project lifecycle.

TABLE II. THE REFERENCE ARCHITECTURE FOR AGENTIC PROJECT MANAGEMENT

| Layer | Main Function | Key Mechanisms | Sources |
| --- | --- | --- | --- |
| Cognitive Reasoning Core | Decides what to do: parsing, task decomposition, causal reasoning, decision synthesis. | Foundation models; supervisory coordinator with specialized sub-agents; inspectable reasoning. | [16], [38], [39], [40], [35], [36] |
| Persistent Memory | Grounds decisions in organizational knowledge and limits unsupported outputs. | Working memory for state; long-term RAG over vector databases (charters, lessons learned, baselines). | [38], [41], [36] |
| Action Interfaces | Observes and changes enterprise systems. | Function calling and APIs to repositories, schedulers, ERP; open tool-use standards. | [3], [36] |
| Orchestration and Guardrails | Controls the loop and keeps authority with humans. | State machines; role-based access; audit trails; human-approval gates and escalation rules (Section V). | [5], [36] |
| Lifecycle Applications | Shows the architecture at work in PM. | Schedule optimization; risk and scope governance; decision support and reporting. | [3], [38], [42] |

## *A. Cognitive Reasoning Core*

The cognitive reasoning core is the decision-making component. Powered by foundation models, it performs semantic parsing, hierarchical task decomposition, causal dependency reasoning, and multi-criteria decision synthesis, functions that recent taxonomies group under the perception, brain, and planning components of an agent [36]. In complex enterprise environments, a single agent tends to lose context as task horizons expand [16], so state-of-the-art designs use multi-agent orchestration [35]. Specialized sub-agents for schedule optimization, cost estimation, regulatory compliance, or stakeholder communication deliberate under a supervisory coordinator agent [38], [39], an approach already applied to agile software project management [38], [39]. Because the core’s recommendations feed managerial decisions, its reasoning must remain inspectable so that project managers can challenge it [40].

### *B. Persistent Memory and Epistemic Grounding*

This layer anchors the core’s reasoning in organizational reality and reduces unsupported or fabricated outputs. It has two tiers. Working memory preserves state variables across multi-turn execution cycles, so the agent keeps track of what it has already done [36]. Long-term memory uses Retrieval-Augmented Generation (RAG) [41] over vector databases that index project charters, historical lessons learned, contractual baselines, and methodological standards [38]. This epistemic grounding keeps autonomous planning aligned with institutional constraints, and its quality depends on how well that organizational knowledge is documented.

### *C. Action Interfaces and Tool Invocation*

Computational agency requires the capacity to observe and modify external system states. Through standardized function-calling protocols and APIs, agents connect to project repositories, scheduling engines, enterprise communication platforms, and Enterprise Resource Planning databases, which lets them ingest live telemetry and execute authorized state transitions [3]. Open standards for tool use are replacing fixed API calls [36]. Because every action can change enterprise state, each call must be authorized and logged by the guardrail layer described next.

### *D. Orchestration Control and Guardrail Layer*

This layer governs the iterative control loop across perception, planning, action, and evaluation, using graph-based state machines and multi-agent execution frameworks. It enforces deterministic policy guardrails, role-based access control, cryptographic audit trails, and conditional human-approval gates before high-impact execution [5]. It is where governance becomes operational: the oversight regimes of Section V are implemented here as approval thresholds and escalation rules, which also helps contain risks such as hallucination in action and prompt injection that the agentic AI literature identifies [36].

### *E. Domain Applications Across the Project Lifecycle*

When deployed across organizational workflows, the four-layer architecture transforms three areas of project management. In dynamic schedule optimization, agents ingest task-completion velocity and resource-availability telemetry, detect schedule deviations in real time, simulate recovery paths, and propose dependency reconfigurations [42]. In proactive risk and scope governance, ambient agents analyze unstructured communication streams alongside structured issue logs to detect emerging bottlenecks or sentiment anomalies, draft risk register entries, and route unapproved feature requests into change-control workflows [3]. In decision support and reporting, agents aggregate heterogeneous operational data into role-specific governance dashboards, translate informal deliberations into structured work breakdown artifacts, and let specialized sub-agents weigh trade-offs between timeline compression and budgetary thresholds, presenting Pareto-optimal alternatives to human decision-makers [38].

## V. SOCIOTECHNICAL GOVERNANCE FRAMEWORK AND THEORETICAL PROPOSITIONS

RQ3 asks how organizations should calibrate human oversight and decision accountability across varying levels of agentic autonomy. The question matters because autonomous execution raises throughput but, when uncalibrated, also creates serious sociotechnical risks. These include cascading execution errors and security exploits through tool invocation [7], [36], epistemic complacency and automation bias [43], [44], unauthorized scope creep, and ambiguity about who is accountable for a decision [6]. Requiring continuous human verification of every action is not a remedy, because it removes the efficiency gains and induces reviewer fatigue [7]. Our answer to RQ3 is that oversight must be proportionate to risk.

To make this principle operational, we draw on the joint optimization logic of Sociotechnical Systems theory [12], [13], the human-oversight requirements of Article 14 of the European Union AI Act [45], and critiques of oversight policies that assume humans can reliably supervise algorithms [46]. Together with recent governance scholarship [6], [40], these sources support stratifying agentic autonomy into three oversight regimes. The level of autonomy granted to a task depends on three criteria: how reversible the task is, how severe its consequences are, and how normatively complex the decision is. Table III summarizes the resulting framework.

The first regime, autonomous execution with auditability, is a human-out-of-the-loop model. It applies to high-volume, deterministic, and fully reversible administrative tasks with negligible operational risk, such as schema formatting, metadata synchronization across repositories, and dispatching routine status notifications. Because errors are cheap to undo, governance relies on immutable audit logging and retrospective exception monitoring [5].

The second regime, bounded analytical execution, combines human-in-the-loop and human-on-the-loop mechanisms. It covers medium-risk analytical workflows in which agents ingest telemetry, diagnose variances, and formulate interventions, for example by revising sprint backlogs, recalibrating risk severity indices, or drafting resource reallocations. Execution requires explicit pre-commitment authorization, or it operates within strict quantitative thresholds with real-time veto capability. This preserves human justificatory authorship over organizational decisions [6]. Because reviewers tend to accept automated advice uncritically [43], [44], this regime asks managers to supply reasons and not only approvals [47].

The third regime, strategic leadership and ethical judgment, enforces a human-in-command architecture. It applies to high-stakes, ambiguous, or normatively complex decisions such as contractual negotiations, interpersonal conflict resolution, organizational change leadership, and final budgetary sign-off. Agentic systems are limited to decision-support roles, and moral, legal, and institutional accountability remains exclusively human [42], [1].

Assigning a task to a regime is a design decision that a PMO takes before deployment and revisits afterwards. Each task type is rated against the three criteria of reversibility, severity of consequences, and normative complexity. When the criteria point to different regimes, the most restrictive one applies. For example, a technically reversible task that involves a sensitive stakeholder decision belongs to the third regime. The guardrail layer of Section IV implements these assignments as approval thresholds and escalation rules, so that the regimes are enforced by the system and do not depend on individual discretion. Audit records from the first regime can then show where agents err, which gives a documented basis for moving a task type to a stricter or a looser regime [5].

Taken together, the three regimes answer RQ3 in three ways. First, the intensity of human oversight increases with risk and does not apply uniformly to every task. Second, accountability stays with people in every regime, but it takes different forms: auditability in the first, co-authorship of reasons in the second, and command in the third [6]. Third, the mere presence of a human reviewer does not guarantee effective supervision, because reviewers may defer to automated advice and policies that assume reliable human oversight can fail in practice [43], [46]. Oversight must therefore be designed so that it prompts reasoning and not only approval. This is what distinguishes the framework from a general appeal to keep a human in the loop.

To turn this framework into an empirical research program, we formulate three falsifiable propositions. Each links a component of the framework to an observable organizational outcome.

Proposition 1 (architectural modularity and epistemic reliability): in complex, multi-dependency project environments, multi-agent architectures with persistent RAG-based memory and specialized sub-agent orchestration will show lower hallucination rates and higher schedule-replanning accuracy than monolithic, stateless generative models [16], [41].

Proposition 2 (risk-stratified oversight and cognitive load): PMOs that align agentic autonomy with risk-stratified governance regimes will achieve higher operational throughput and lower managerial cognitive fatigue than organizations that apply uniform human-in-the-loop verification to all workflows [7].

Proposition 3 (justificatory authorship and accountability): in medium-risk analytical workflows, requiring managers to validate and co-author the causal rationale behind agent recommendations, and not merely to approve them, will reduce automation complacency and preserve institutional accountability [47].

TABLE III. RISK-STRATIFIED OVERSIGHT REGIMES AND RELATED PROPOSITIONS

| Regime | Task Profile | Oversight and Accountability | Prop. |
| --- | --- | --- | --- |
| 1. Autonomous execution with auditability | Reversible, deterministic, high-volume administrative tasks (e.g., metadata synchronization, status notifications). | Human-out-of-the-loop; audit logging and retrospective exception monitoring [5]. | P2 |
| 2. Bounded analytical execution | Medium-risk analytical tasks (e.g., backlog revision, risk re-scoring, resource reallocation drafts). | Human-in-the-loop and on-the-loop; pre-commitment authorization or thresholds with veto; managers supply reasons [6], [47]. | P2, P3 |
| 3. Strategic leadership and ethical judgment | High-stakes, ambiguous, or normatively complex decisions (e.g., negotiations, change leadership, budget sign-off). | Human-in-command; agents only support decisions; accountability remains human [1], [42]. | P2 |
| Architectural basis (Section IV) | Multi-agent systems with persistent memory and guardrails. | Reliability of the technical layer that the regimes rely on [16], [41]. | P1 |

## VI. DISCUSSION, CONTRIBUTIONS, AND FUTURE RESEARCH AGENDA

### *A. Theoretical Contributions*

The paper makes four contributions to Information Systems and Project Management scholarship, each tied to a research question. The first answers RQ1. The taxonomy separates discriminative prediction, reactive content synthesis, and stateful agentic orchestration along cognitive and operational dimensions, using terms that do not depend on commercial product names (Section III). This vendor-neutral vocabulary gives researchers a stable basis for building on each other’s work.

The second contribution answers RQ2. It extends Design Science Research in project management [11], [19] with a modular reference architecture for LLM-based multi-agent systems (Section IV). Instead of treating AI as a black-box tool, the architecture shows how the reasoning core, the two-tier memory, the standardized API interfaces, and the guardrail layer work together to sustain long-horizon project execution. Proposition 1 turns this design into a testable claim about reliability.

The third contribution answers RQ3 and concerns Sociotechnical Systems theory [12], [13]. Classical STS literature assumed passive technological tools operated by human actors, whereas autonomous agents act as semi-independent participants in organizational workflows. The three oversight regimes extend the idea of joint optimization by suggesting that sociotechnical balance depends on matching the autonomy given to an agent to the reversibility, severity, and normative complexity of the task. Proposition 2 states the expected organizational outcome of this matching.

The fourth contribution also answers RQ3 and concerns algorithmic governance. It applies the concept of justificatory authorship to project decision-making [6]. By separating routine auditability, bounded co-authorship, and human-in-command leadership, the framework offers a way to counteract automation bias [43] and to keep institutional responsibility with people in AI-augmented enterprises. Proposition 3 states how requiring managers to give reasons should affect complacency and accountability.

### *B. Managerial and Practical Implications*

For PMO directors, enterprise architects, and project practitioners, moving from conversational assistants to Agentic AI is closer to an organizational redesign than to a software purchase. Three implications follow. First, the project manager’s role changes. As routine scheduling updates, telemetry aggregation, and administrative follow-ups pass to autonomous agents, the project manager moves from operational coordinator toward sociotechnical system architect, ethical governor, and strategic negotiator [42], [48]. This shift calls for training in prompt governance, validation of causal reasoning, and cross-functional stakeholder alignment, and for AI literacy that lets employees use GenAI meaningfully and responsibly [32].

Second, the architecture from RQ2 depends on the quality of organizational knowledge. Project charters, lessons learned, and baseline metrics that are fragmented or undocumented give a RAG memory layer little to work with [41], so keeping them in structured repositories becomes a form of epistemic infrastructure. Without clean data pipelines and well-defined API telemetry, multi-agent systems may amplify organizational noise instead of resolving coordination bottlenecks. This is also the condition under which Proposition 1 can be expected to hold.

Third, the regimes from RQ3 should be built into the design before agents receive write access to production systems. In practice this means role-based access control, granular permission boundaries, and immutable audit trails within the orchestration layer, together with clear escalation thresholds between human-on-the-loop monitoring and human-in-the-loop approval. These measures let organizations gain operational speed while protecting critical project baselines from unverified autonomous modifications. Regulated sectors such as finance, where AI adoption raises security, algorithmic bias, and regulatory-compliance concerns, point in the same direction [49].

### *C. Limitations and Future Research Directions*

The study also has limits that define its research agenda. The taxonomy, architecture, and oversight regimes are derived from interdisciplinary literature through conceptual theory-building and design science, and the propositions have not yet been examined with data from live organizational settings. Their performance across industry sectors and project methodologies is the next object of study.

Three empirical directions follow. The first is a benchmark-based evaluation of Proposition 1 that compares multi-agent architectures with persistent memory against monolithic generative models on hallucination rates and schedule-replanning accuracy [3], [5]. The second is a set of controlled experiments and field simulations to test Propositions 2 and 3, measuring throughput, managerial vigilance, trust calibration, cognitive fatigue, and error detection across oversight interfaces and user profiles [34]. The third is a set of longitudinal case studies of how PMOs build the dynamic capabilities to adopt agentic systems and reassign tasks between the three regimes over time [1].

## VII. CONCLUSION

Agentic AI changes what project management systems can do. Earlier waves of digitalization automated isolated calculations or sped up document drafting. Agentic systems add persistent, goal-directed actors that perceive project telemetry, plan multi-step interventions, and act across enterprise software [4], [5]. This paper addressed the conceptual, architectural, and governance questions that this change raises for Project Management Offices.

The findings answer the three research questions. For RQ1, a vendor-neutral taxonomy based on cognitive function and operational autonomy separates discriminative and predictive AI, reactive generative AI, and stateful agentic AI, and so replaces product labels with analytical categories (Table I). For RQ2, a reference architecture with four layers, a cognitive reasoning core, persistent memory, action interfaces, and an orchestration and guardrail layer, specifies what stateful multi-agent systems require to operate in PMO environments (Table II). For RQ3, three risk-stratified oversight regimes link the autonomy granted to a task to its reversibility, severity, and normative complexity, and keep accountability with people in a form suited to each regime (Table III).

The framework also yields three testable propositions. Proposition 1 holds that modular architectures with persistent memory are more reliable than monolithic generative models in complex project environments. Proposition 2 holds that risk-stratified oversight raises throughput and lowers reviewer fatigue relative to uniform human verification. Proposition 3 holds that requiring managers to give reasons reduces automation complacency and preserves accountability. These propositions move the field from product labels to claims that can be tested. They also suggest an adoption path for PMOs: start with tasks in the first regime, collect audit evidence, and extend autonomy where the evidence supports it [5].

Together, these results show that the central governance question is not whether humans remain in the loop but how their oversight is designed. Oversight that is proportionate to risk and requires managers to give reasons, and not only approvals, preserves both efficiency and accountability. For practitioners, the framework offers a basis for deciding which tasks to delegate, which guardrails to build, and which skills project managers need as they move from operational coordination toward system architecture and ethical governance [42], [48]. For researchers, the three propositions turn the framework into a testable program on architectural reliability, oversight calibration, and justificatory authorship.